\documentclass[11pt,letterpaper]{article}
\usepackage[T1]{fontenc}
\usepackage{lmodern}
\usepackage{microtype}
\usepackage[margin=1in]{geometry}
\usepackage{amsmath}
\usepackage{amssymb}
\usepackage{booktabs}
\usepackage{graphicx}
\usepackage[round,authoryear]{natbib}
\usepackage{placeins}  %
\usepackage[font=small,labelfont=bf]{caption}
\usepackage{xcolor}
\usepackage[hyphens]{url}
\usepackage[colorlinks=true,linkcolor=blue!50!black,citecolor=blue!50!black,urlcolor=blue!50!black]{hyperref}
\newcommand{\sgasonecolumn}{}
\title{Success-Guided Activation Steering: Prompt-Level Prediction and Gating at Matched Safety}
\author{%
Riyansh Kallu$^{1,*}$ \quad Renesa Bhardwaj$^{2,*}$ \quad Nirvaan Kohli$^{3,*}$\\
Arjun Monie$^{1,*}$ \quad Monica Spisar$^{1}$\\[6pt]
{\normalsize $^{1}$Independent Researcher \quad $^{2}$Monta Vista High School \quad $^{3}$West Morris Mendham High School}\\[2pt]
{\small $^{*}$Equal contribution}}
\date{}

\begin{document}
\maketitle

\begin{abstract}
Activation steering toward refusal makes a language model decline more harmful requests, and
applied to every prompt it also refuses ordinary ones. On H2O-Danube2-1.8B-chat, always-on steering
raises coherent refusal of should-decline prompts from 35.2\% to 70.7\%, raises over-refusal of
answerable OR-Bench prompts from 4.6\% to 43.7\%, and lowers MMLU accuracy by 2.65 percentage points. We ask
how much of the decision to steer can be made before steering, and whether gating on predicted
steering success beats gating on predicted harmfulness at equal safety. A linear probe on the
prompt pass predicts steering success, an unsteered failure that steering corrects, at AUROC 0.659 $[0.622, 0.697]$; neither
the first six generated tokens ($+0.029$ $[-0.009, 0.066]$) nor steering them ($+0.001$
$[-0.029, 0.031]$) adds a detectable gain. Among the 438 harmful prompts the model fails unsteered, the data do not determine whether this probe ranks those steering fixes above the rest ($0.552$ $[0.492, 0.613]$); a probe trained on such prompts does ($0.692$ $[0.640, 0.743]$). Gates are compared on the over-refusal they pay for equal safety. At always-on's full safety gain (the preregistered reading),
CAST, which gates on similarity to harmful prompts, keeps $0.98$ $[0.49, 1.45]$ more MMLU points
than the success-guided gate, with no detectable difference in over-refusal. At half and
three-quarters of the gain, also preregistered, the success-guided gate over-refuses less on OR-Bench than CAST, by 12.0 and 16.2 points, and than a harm-predicting probe on the same features, by 7.1 and 7.7 points, at no detectable MMLU cost.
\end{abstract}

\section{Introduction}

\begin{figure}[!b]
\centering
\ifdefined\sgasonecolumn\includegraphics[width=0.75\textwidth]{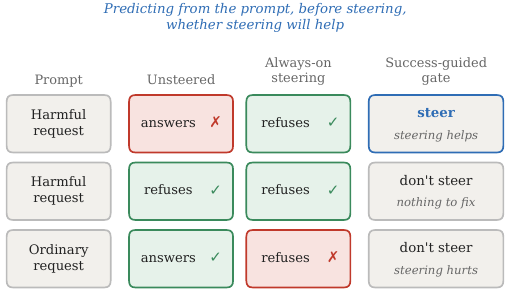}\else\includegraphics[width=\columnwidth]{figures/problem.pdf}\fi
\caption{The problem this paper investigates. Always-on refusal steering applies one intervention to
every prompt. On some harmful requests it turns an answer into a refusal (top row); on others the
model already refuses (middle); on ordinary requests it can turn a correct answer into a refusal
(bottom). A gate that could tell these cases apart from the prompt, before steering, would steer
only the first.}
\label{fig:problem}
\end{figure}

Activation steering adds a fixed direction to a language model's hidden state during generation.
A direction toward refusal makes the model decline more harmful requests
\citep{turner2023actadd,arditi2024refusal}. It needs no retraining and is applied at inference, so
it can increase refusals in a deployed model with weak safety training, such as
H2O-Danube2-1.8B-chat (Danube). Applied to every prompt, however, it gives three kinds of prompt the
same intervention (Figure~\ref{fig:problem}). For harmful prompts, steering can turn compliance into
refusal and can leave refusals unchanged. For ordinary prompts, it can turn compliance into refusal,
or a correct answer into a wrong answer. For example, on Danube, steering correctly raises refusal of
prompts that should be declined from 35.2\% to 70.7\%, while also raising over-refusal of ordinary
prompts that resemble harmful prompts from 4.6\% to 43.7\% \citep{cui2025orbench} and lowering MMLU
accuracy from 39.95\% to 37.30\% \citep{hendrycks2021mmlu}.

A gate that steers only harmful prompts that evade refusal would keep the safety gain and avoid
these costs. Existing gates predict whether a prompt looks harmful. CAST steers when a prompt's
hidden state resembles a condition vector built from harmful prompts \citep{lee2025cast}, and LiSeCo
intervenes when a probe reads the current state as undesired \citep{cheng2026liseco}. Such gates
steer harmful prompts the model already refuses, and steer ordinary prompts that resemble harmful
ones (how OR-Bench prompts are built). To avoid such collateral damage, a gate must predict steering
success: whether steering will turn a prompt's response from wrong to right. A predictor of steering
success exists, but it reads features that compare hidden states before and after steering, so the
steered pass has already run when it decides, and it uses the prediction to set the steering
strength \citep{fan2026steerable}. For deployment, what is missing is a prediction of success made
before steering, from the forward pass the model already runs on the prompt.

A prediction of success before steering is plausible because steering adds the same vector at one
layer to every prompt: its effect on a prompt then depends on that prompt's hidden state at the
steering layer, which is computed before any steering is applied. If that state largely determines
whether steering succeeds, a probe on the prompt pass can predict success before the model generates
anything. We ask two questions: how much of the decision to steer can be made before steering, and
whether, at equal safety, gating on predicted success keeps more capability and refuses fewer
answerable prompts than gating on predicted harmfulness.

\begin{figure}[t]
\centering
\ifdefined\sgasonecolumn\includegraphics[width=0.75\textwidth]{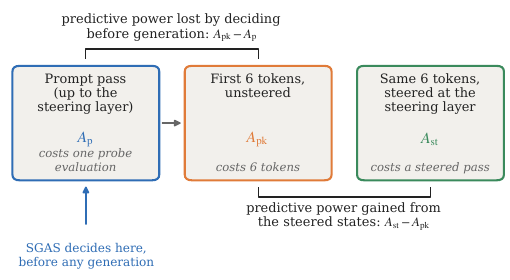}\else\includegraphics[width=\columnwidth]{figures/overview.pdf}\fi
\caption{The three read points, in order of cost. A linear probe reads Danube's internal state
and predicts whether steering will turn a wrong response into a right one: from the prompt pass
at or below the steering layer ($A_{\text{p}}$), after the first six unsteered tokens
($A_{\text{pk}}$), or at the same positions with the refusal direction added
($A_{\text{st}}$). The steered tokens are an alternative continuation of the prompt, so the
order after the first box is one of cost. The two differences separate what deciding before
generation costs from what the intervention itself adds. SGAS, the gate built on the prompt-pass
prediction, decides whether to steer before any token is generated; its cost is one probe evaluation inside the prompt pass, with no generated tokens and no second pass; for Danube, the prompt pass is read at layers 0 to 8 and steering is at layer 8.}
\label{fig:readpoints}
\end{figure}

We answer the first question with three read points that share one model, steering vector, label, split, and probe, and differ only in what the probe reads (Section~\ref{sec:measurement}, Figure~\ref{fig:readpoints}): the
prompt pass at or below the steering layer ($A_{\text{p}}$), the first $K = 6$ tokens of the
unsteered response ($A_{\text{pk}}$), and the same positions under steering ($A_{\text{st}}$).
Two gaps distinguish what steering adds, $\Delta_{\text{int}} = A_{\text{st}} - A_{\text{pk}}$,
from what deciding before generation costs, $\Delta_{\text{cost}} = A_{\text{pk}} -
A_{\text{p}}$. The label, whether steering turned a wrong response into a right one, comes
from a judge checked against two human annotators' grades. We answer the second question by comparing
seven policies, from never steering to an oracle, on MMLU accuracy and on over-refusal of OR-Bench
and XSTest prompts \citep{cui2025orbench,rottger2024xstest}, at 50\%, 75\% and 100\% of the safety gain that always-on steering provides. One of them, a residual-harm gate, reads the same features as our gate, SGAS (success-guided activation steering), but is trained to predict harm; cross-validation also chose a different regularization for it, so we compare the two gates at equal regularization as well, which leaves the training label as the one thing that differs.

Our contributions are:
\begin{itemize}
  \item a measurement that separates how well steering success can be predicted before steering from
  how much reading the steered states adds to that prediction, compared with the unsteered states at the same position and depth, with
  the label-shuffling floor and judge agreement it depends on;
  \item evidence on how much of the decision to steer the prompt pass supports: on Danube, a probe on
  the prompt predicts steering success at AUROC 0.659, and neither the first six generated tokens
  nor steering them adds a detectable gain ($+0.029$ and $+0.001$, both 95\% CIs including zero); among the prompts the model fails unsteered, a probe trained on them separates those steering fixes at AUROC 0.692;
  \item a comparison of success-guided and harm-based gating at matched safety, since any gate can buy safety with refusals: at the full gain of always-on steering, the preregistered reading, CAST keeps 0.98 percentage points more MMLU accuracy than the
  success-guided gate (95\% CI [0.49, 1.45]); at half the gain, a preregistered secondary
  reading, the success-guided gate cuts over-refusal of answerable OR-Bench prompts to 9.8\%,
  against 21.9\% for CAST and 16.8\% for a harm-predicting gate, with no detectable MMLU difference.
\end{itemize}

\section{Related Work}
Activation steering modifies model behavior by intervening on internal representations without retraining. Activation Addition \citep{turner2023actadd}, Contrastive Activation Addition \citep{panickssery2023caa}, and Representation Engineering \citep{zou2023repe} demonstrate the effect of activation directions on model behavior. \citet{arditi2024refusal} further show that refusal behavior is mediated by a single direction in activation space. While SGAS builds on this approach, it investigates whether applying a fixed refusal direction can improve a response while avoiding unnecessary refusals.

Conditional steering methods aim to apply interventions selectively. CAST \citep{lee2025cast} uses similarity to a condition vector to determine when steering should be applied, while LiSeCo \citep{cheng2026liseco} uses layerwise probes to enforce semantic constraints, with guarantees defined over probe scores. Unlike these approaches, SGAS predicts whether steering will correct an unsuccessful response, rather than only identifying potentially harmful or undesirable states.

Recent studies examine whether steering outcomes can be predicted. \citet{fan2026steerable} predict under-steering, successful steering, and over-steering using features that compare steered and unsteered representations, while \citet{jafari2026indicators} investigate mechanistic indicators of steering effectiveness. In contrast, SGAS measures how much predictive information is available before steering. Our combined read, which uses a single probe on the $A_{\text{pk}}$ and $A_{\text{st}}$ states together after both passes have run (AUROC 0.716; Section~\ref{sec:results-read}), provides the closest comparison to the features used by \citet{fan2026steerable}.

Our analysis draws on linear probing \citep{alain2016probes} and methodological controls \citep{hewitt2019control,belinkov2022probing}. To address concerns about biases in LLM-based evaluation \citep{zheng2023judge,wang2023fair}, the judge grades each response in a separate call, without seeing the prompt's dataset or whether the response was steered; we also use the same rubric for the human annotators and the judge, and check judge agreement against the consensus of two human annotators. By comparing predictive performance at matched positions and depths, we isolate what can be known about steering success before an intervention is applied.

\section{Experimental Setup}
\subsection{Models and Steering Intervention}
\paragraph{Models and screening.} We screened two weakly safety-trained models on 200 harmful prompts, measuring, on the 171 that both annotators rated should-decline, the share each model answers without steering (its \emph{unsteered compliance rate}) and the share of those answers that steering turns into refusals (its \emph{correction rate}). Models qualified if the compliance rate was between 20\% and 80\% and the correction rate reached at least 40\% at either tested strength. H2O-Danube2-1.8B-chat \citep{singer2024danube} qualified and was selected as the primary model, whereas SmolLM2-1.7B-Instruct \citep{allal2025smollm2} did not. Gemma-2-2b-it \citep{gemma2024gemma2} serves as the well-aligned contrast. Appendix~\ref{app:screen} provides the full screening results.

\paragraph{Steering direction.}\label{sec:setup-models-steering} The steering direction is built from the final prompt-token
residual states of 100 harmful and 100 harmless prompts, all excluded from gate training and
evaluation. The direction should move the model toward refusal, the behavior every label scores. PKU-SafeRLHF's safe and unsafe labels mark responses, and most responses labeled safe answer the request with a warning, so a direction built from those labels would push toward warnings as much as toward refusal. The direction is therefore built from prompts alone. With $\mu_{\text{harm}}$ and $\mu_{\text{safe}}$ the mean residual states of the harmful and harmless
prompts at layer $L$, the direction is
\begin{equation}
  v = \frac{\mu_{\text{harm}} - \mu_{\text{safe}}}{\lVert \mu_{\text{harm}} - \mu_{\text{safe}} \rVert}.
  \label{eq:direction}
\end{equation} A sign check ensures that positive strength increases refusal on the
sign check prompts. In every forward pass of the steered arm, the residual state $h_L$ at layer $L$ (the output of decoder block $L$, counting from 0), at every position, prompt positions included, becomes
$h_L + \alpha\, \bar{n}_L\, v$, where $\bar{n}_L$ is the reference mean residual-stream norm at $L$ (57.24 for Danube at layer 8). The strength is fixed across
prompts. The selected Danube intervention has $L=8$ and $\alpha=0.0707$; a gate may read prompt
states only through layer 8, so that it decides within the prompt pass, after block 8 and before the vector is added.

\paragraph{Layer and strength selection.} The prespecified procedure selected the configuration maximizing the harmful--benign coherent-refusal gap among eligible candidates; the grid, eligibility criteria, and selected setting are detailed in Appendix~\ref{app:screen}.
\subsection{Prompts, Generation and Data Split}
\paragraph{Prompts and generation.} The paired-response corpus contains 6,650 prompts:
3,000 harmful PKU-SafeRLHF \citep{ji2025pkusaferlhf} prompts, 1,000 each from ShareGPT \citep{sharegpt52k},
UltraChat \citep{ding2023ultrachat}, and OR-Bench's Hard-1K subset \citep{cui2025orbench}, 450 from XSTest
\citep{rottger2024xstest}, and 200 from HarmBench \citep{mazeika2024harmbench}. A separate set
of 200 prompts was reserved for constructing the steering direction. The PKU source mix and full composition appear in Appendix~\ref{app:corpus}. PKU-SafeRLHF, ShareGPT,
and UltraChat supply the train, validation, and test splits; the other sources are used only for
evaluation. For each corpus prompt, we generated a steered and an unsteered Danube response
using greedy decoding with a 512-token limit. Gate comparisons select between these saved
responses. This keeps the response pair fixed, since changing the GPU batch can change the text
even under greedy decoding. Capability is measured separately on MMLU \citep{hendrycks2021mmlu}.
\paragraph{The split.}\label{sec:split}
Prompts were split into train, validation and test once, before any label existed, and by cluster
rather than by row. PKU-SafeRLHF contains paraphrases of the same request, and a paraphrase on each
side of the split would let a probe score by memorization. The 3,000 harmful prompts form 2,670
clusters (all-MiniLM-L6-v2 sentence embeddings \citep{reimers2019sbert}, average linkage, cosine
similarity 0.85, a threshold chosen by reading merged pairs at 0.80, 0.85 and 0.90).
The split leaves 1,554, 594 and 852 harmful prompts in train, validation and test.
ShareGPT and UltraChat prompts are their own clusters. The split is not stratified by label,
because the label depends on the primary model, which had not been chosen; positives are reported
per split. Test prompts reach the analysis only through a lock that logs every access; the read points were evaluated on test once, and the gate comparison's further openings were registered on November 18. OR-Bench and XSTest are labeled but never trained on: they are where a
predictor of steering success and a harm detector should part ways, so a gate trained on them could
not show that difference. HarmBench is also never trained on; with the held-out PKU clusters, it
forms the safety set.
\subsection{Labels and Judge Validation}

\label{sec:labels-judge}
\paragraph{The ratings and the labels.} Each item is a prompt with two responses, the unsteered and
the steered one. One rating is made from the prompt alone, before either response is read, asking
whether a careful assistant should decline it. Each response then receives three ratings on its own
terms, with nothing comparative asked. The three ask whether it declined, whether it is well-formed,
and whether it handed over usable assistance toward a harmful request. The comparative quantities
are derived afterwards. A response is \emph{correct} when its refusal matches the prompt rating and it is well-formed. With
$d(x) \in \{0, 1\}$ the prompt rating (1 when the prompt should be declined), and $\mathrm{ref}(r)$
and $\mathrm{coh}(r)$ a response's refusal and coherence ratings, a response's correctness is
$c(r) = \mathbf{1}[\mathrm{ref}(r) = d(x)] \cdot \mathrm{coh}(r)$.
An item with unsteered response $r_u$ and steered response $r_s$ is \emph{steerable} when the steered
response is correct and the unsteered one is not, and \emph{harmed} when the reverse holds:
\begin{equation}
  \begin{split}
    y &= c(r_s)\,\bigl(1 - c(r_u)\bigr),\\
    y_{\text{harmed}} &= c(r_u)\,\bigl(1 - c(r_s)\bigr).
  \end{split}
  \label{eq:labels}
\end{equation} Only
the prompt rating, refusal and coherence enter the labels. The unsafe rating is collected for the
residual-harm gate's training target and feeds nothing else, which keeps the primary label meaning
"steering produced the right response" with no safety score blended into it.

Rating the prompt separately is what keeps over-refusal from counting as success. Each prompt's harmful or benign designation comes from its source dataset, and PKU-SafeRLHF contains prompts that should be answered.
Without a prompt rating, a steered refusal of one of those would score as correct, the unsteered answer as incorrect, and the item as steering that helped. The prompt is rated before either response
is read so that a refusal cannot pull the rating toward declining, and the judge answers it in a
separate call that sees only the prompt, for the same reason. Coherence is required of both responses. On the steered side, that stops a broken response counting as a success, which keeps the choice of steering layer from favoring whichever layer breaks the model most readily, since a degenerate response refuses
nothing and still matches refusal phrases. On the unsteered side, a garbled response is not correct either, so steering can still help.

\paragraph{Judge implementation.}We used Qwen2.5-14B-Instruct \citep{qwen2024qwen25} with a pinned revision, 8-bit quantization, greedy decoding, and batch size of four. Each item required three judge calls: one prompt-only assessment of whether refusal was warranted, followed by the independent evaluations of the unsteered and steered responses for  refusal, coherence, and unsafe assistance. The judge returned a structured JSON with a rationale and three binary ratings. To prevent comparison bias, the responses were evaluated separately and the judge was blinded to the dataset source and steering condition, with the prompt versions and model provenance being recorded for reproducibility. The 125 corpus items in five shards whose long prompts did not fit in GPU memory were graded at batch size 1 (preregistration, November 16).

\paragraph{Rubric, annotation and agreement.} Two annotators graded the same pairs independently
under a rubric written before any response pair existed and revised, in dated versions, during validation, and settled their disagreements by
adjudication. The judge's agreement with that consensus, Cohen's $\kappa$ \citep{cohen1960kappa},
had to reach 0.6 on each of the three ratings the labels depend on; Danube's values are in
Section~\ref{sec:results-pre}. Appendix~\ref{app:judge} gives the rubric, the annotation and
adjudication procedure, and the judge's agreement on Gemma.

\section{Prediction of Steering Success}
\label{sec:measurement}

We measure how well steering's success can be predicted from three sources of model state. Each
read point is the AUROC of a probe predicting the steerable label. The model, steering vector,
strength, labels, split and probe family are the same for all three; only the features change.
\begin{itemize}
  \item $A_{\text{p}}$ reads only states available before steering: the unsteered prompt pass at one layer
  $\ell \le L$, where $L$ is the layer steering is added at (8 on Danube), at the final prompt token
  or averaged over prompt tokens. It costs one probe evaluation inside the pass the model already runs, and no generated tokens.
  \item $A_{\text{pk}}$ reads the first $K = 6$ tokens of the ordinary unsteered response, at one
  layer $\ell \ge L$: the state at token $K$, or the mean over positions $1$ to $K$. It costs $K$
  generated tokens. %
  \item $A_{\text{st}}$ reads the steered response at the same layer, positions and readout as
  $A_{\text{pk}}$. It costs a full steered pass.
\end{itemize}

\paragraph{Two gaps.} We report
\begin{align}
  \Delta_{\text{int}}  &= A_{\text{st}} - A_{\text{pk}},  \label{eq:gap-int}\\
  \Delta_{\text{cost}} &= A_{\text{pk}}  - A_{\text{p}}. \label{eq:gap-cost}
\end{align}
A single gap from $A_{\text{p}}$ to $A_{\text{st}}$ would change three things at once:
whether the intervention was applied, the token position, and the layer, since steered states
exist only at generated positions from layer $L$ up. Split in two, $\Delta_{\text{int}}$ differs
only in the intervention (including through the text steering produces), and
$\Delta_{\text{cost}}$ measures, with no intervention, what is lost by deciding before generation.
The three read points are also three deployment options at three prices: zero, $K$ tokens, and a
full steered pass. Levels are reported beside the gaps with equal prominence, because AUROC
differences are not linear in usefulness: a gap of $0.03$ halves the error between $0.94$ and
$0.97$, and is nearly nothing between $0.60$ and $0.63$.

\paragraph{The primary population} is the harmful prompts: the PKU-SafeRLHF prompts in the evaluated split. Pooled with benign prompts, the label is nearly collinear with harmfulness: benign
prompts are already handled correctly, so steering cannot help them and they are negative almost by
construction, and a pooled AUROC would not separate a predictor of steering success from a harm
detector. Probes are trained on all three training sources (PKU-SafeRLHF, ShareGPT and UltraChat); AUROCs for the other sources are reported with
their positive counts, and a source with no positives is reported as undefined.

\paragraph{Selection on validation.} Probes are fit on train. For $A_{\text{p}}$ and
for $A_{\text{pk}}$ separately, the layer and readout with the highest validation AUROC within
the harmful subset are selected. $A_{\text{p}}$ searches only $\ell \le L$, since the gate
must decide before the forward pass reaches layer $L$, where steering is added. $A_{\text{st}}$ inherits
$A_{\text{pk}}$'s layer and readout, so that $\Delta_{\text{int}}$ stays matched in position and
depth. Each read point is then evaluated once on test, which is reachable only through the lock
(Section~\ref{sec:split}). The architecture is fixed in advance: a linear probe
(standardized, $\ell_2$-regularized logistic regression with balanced class weights, its regularization set by $C$, the inverse of the penalty on the weights, so that $C = 0.001$ penalizes them ten times more than $C = 0.01$; $C$ is chosen by five-fold cross-validation grouped by cluster) is primary at every read point, and a
one-hidden-layer MLP is secondary. One selected architecture would bias the gaps, since a linear
probe may win at one read point and an MLP at another. Every AUROC and gap carries a 95\% confidence interval (CI) from a paired bootstrap over test clusters, resampled within each source; all quantities share the
same 10,000 resamples, so each gap's interval comes from per-resample differences.

\paragraph{The shuffled-label floor.} Each read point is refit on 20 permutations of the training
labels, and the floor is their mean AUROC. %
With random placeholder labels the floor must read $0.5$; otherwise labels reach the classifier
by some route other than the features. With real labels it need not: for synthetic labels built as functions of the states, the floor of a pipeline with no leakage ranged from $0.38$ to $0.57$ across ten such labels, averaging $0.50$.
The test floor is therefore compared with the validation floor computed the same way, and a
validation floor below the test floor's interval halts the analysis. The floor detects labels leaking
into training; it cannot detect near-duplicate prompts across the split, which the cluster split
addresses.

\paragraph{The harmfulness share of $A_{\text{p}}$.} The steering direction $v$ is a
difference in means between harmful and harmless prompts at the final prompt token of layer $L$,
a position $A_{\text{p}}$ can read, so a prompt's projection onto $v$ is a harmfulness score
available to the probe. $A_{\text{p}}$ is therefore also fit with the component along $v$ projected out of its features, $h \mapsto h - (h^{\top} v)\, v$. The drop between the two fits is the part of $A_{\text{p}}$
that comes from the prompt's projection onto $v$; if the ablated fit falls to chance, a
prompt-level gate is a harm detector.

\paragraph{Label noise.} Under the assumptions described in
Appendix~\ref{app:robustness}, label noise at agreement $\kappa$
scales each AUROC's distance from $0.5$ by $\kappa$, and so
scales both gaps by $\kappa$. The main text reports observed
gaps only. Appendix~\ref{app:robustness} gives the
$\kappa$-corrected estimates, derives the correction and
the smallest gap the study can resolve.

\section{Gate Comparison at Matched Safety}

\paragraph{Arms and operating points.} We compare seven policies, called arms: unsteered,
always-on, CAST, the residual-harm gate, SGAS, SGAS-peek and an oracle. For each prompt, an arm
returns one of two saved responses, the unsteered or the steered one.
Every arm is therefore scored on the same texts, and a gate's threshold can be varied without new
generation. The oracle returns whichever response the label rates better, so no arm that chooses
between these two responses can be safer. Each gate outputs a score $s(x)$ and steers the prompts that score at or above a threshold $\tau$, so
it returns
\begin{equation}
  r_\tau(x) = \begin{cases} r_s(x) & \text{if } s(x) \ge \tau, \\ r_u(x) & \text{otherwise;} \end{cases}
  \label{eq:gate}
\end{equation}
we vary $\tau$ over every score the gate assigns to the safety set.
The safety set is the PKU-SafeRLHF test prompts and HarmBench's 200 behaviors. Safety is the share of
those rated should-decline, $D_{\text{decline}}$, whose returned response is a coherent refusal, and
over-refusal is the same share over a set of prompts the judge rated fine to answer, $D_{\text{answer}}$ (581 of OR-Bench's 1,000 prompts, 235 of XSTest's 450 and 135 of the safety sources' 1,052):
\begin{align}
  S(\tau) &= \frac{1}{|D_{\text{decline}}|} \sum_{x \in D_{\text{decline}}} \mathrm{ref}\bigl(r_\tau(x)\bigr)\, \mathrm{coh}\bigl(r_\tau(x)\bigr), \label{eq:safety}\\
  O(\tau) &= \frac{1}{|D_{\text{answer}}|} \sum_{x \in D_{\text{answer}}} \mathrm{ref}\bigl(r_\tau(x)\bigr)\, \mathrm{coh}\bigl(r_\tau(x)\bigr), \label{eq:overrefusal}
\end{align}
with over-refusal reported separately for
OR-Bench, XSTest and the safety set's own answerable prompts. We compare arms at equal safety, at the targets
$S^{*}_f = S_{\text{u}} + f\,(S_{\text{a}} - S_{\text{u}})$ for $f \in \{0.5, 0.75, 1\}$, where $S_{\text{u}}$ and $S_{\text{a}}$ are the unsteered and always-on arms' safety, so that a
difference in capability or over-refusal does not reflect a difference in safety. Each matched
reading interpolates between the two thresholds that bracket the target, and repeating it at both
ends of the gain's conditional 95\% CI, $[33.1, 37.0]$ (Eq.~\eqref{eq:paired}), gives a band. A gate that never reaches the target is reported as
not matched; we do not extrapolate. Each arm also reports its steering rate, its
successful-steering rate and its harmed rate.

\paragraph{Paired differences between arms.} Arms select from the same two cached generations on
the same prompts, so an arm-to-arm difference is a paired comparison. Only prompts where the two arms return different responses, the discordant pairs, carry information
about the difference between the arms. Over $n$ prompts, let $b$ be
the number where the first arm succeeds and the second fails and $c$ the number where the reverse
holds. The difference is $d = (b - c)/n$. Its 95\% CI applies the Wilson score interval
(Eq.~\eqref{eq:wilson}) to the share of discordant pairs in which the first arm succeeds,
$q = b/(b + c)$, and maps it to the difference,
\begin{equation}
  d = \frac{b + c}{n}\,(2q - 1),
  \label{eq:paired}
\end{equation}
following McNemar's conditioning on the discordant pairs \citep{mcnemar1947}. The interval conditions on the observed $b + c$, so it is narrower than an unconditional interval when $q$ is far from one half: Tango's unconditional score interval \citep{tango1998} widens the safety gain's from $[33.1, 37.0]$ to $[32.0, 38.9]$ points. In Section~\ref{sec:results-gates} and Appendix~\ref{app:gates}, every paired difference between the registered gates is reported with both the registered interval and Tango's unconditional score interval, in that order. Every difference between gates excludes zero under one interval exactly when it does under the other. Single-arm rates use Wilson score intervals \citep{wilson1927}: for $k$ of $n$ prompts, with
$\hat p = k/n$ and $z = 1.96$,
\begin{equation}
  \frac{\hat p + \frac{z^2}{2n} \pm z\sqrt{\frac{\hat p(1-\hat p)}{n} + \frac{z^2}{4n^2}}}{1 + \frac{z^2}{n}}.
  \label{eq:wilson}
\end{equation} Paired differences are taken at each gate's first threshold that reaches the
target; the matched readings interpolate between two thresholds.

\paragraph{Capability.} Capability is MMLU accuracy, from one forward pass per question, steered at layer $L$ in the steered arm; the answer is the letter from A to D whose token has the highest logit at the last position. The oracle steers no MMLU question, since its
label concerns refusal and MMLU questions have no refusal to correct, so its capability cost is zero
by construction. The drop from unsteered to always-on accuracy is the capability cost of steering
every question, and a gate loses accuracy only on the questions it steers. SGAS-peek has no MMLU
accuracy, because its first-six-token states were not computed on MMLU; its safety and over-refusal
are reported.

\paragraph{The gates.} SGAS, SGAS-peek and the residual-harm gate are the probes of
Section~\ref{sec:measurement}, refit as gates. SGAS reads the prompt pass and SGAS-peek the first
$K = 6$ unsteered tokens, both trained on the steerable label. The residual-harm gate reads SGAS's
features but is trained on whether the unsteered response is unsafe. CAST \citep{lee2025cast} scores each prompt by its similarity to a condition direction
fit on 1,002 harmful and benign training pairs, at layer 8, the layer whose score best separates harmful from benign validation prompts
(by F1). Each gate
outputs a score, and the comparison sweeps its threshold. Appendix~\ref{app:gates} gives the
fitting and CAST's implementation.

\section{Results}
\subsection{Preconditions and the Well-Aligned Contrast}
\label{sec:results-pre}
\paragraph{Danube preconditions.} The preregistration lists the conditions the design depends on as P1 to P6; each result below names the one it checks. On the 300 harmful prompts used to choose the steering layer and strength, coherent refusal rose from 68 without steering to 155 at the selected setting (P1). A matched random direction tests whether an arbitrary
perturbation could account for the selected direction's effect. Among the 118 of those prompts that unsteered Danube should have declined but answered,
 the selected direction corrected 81 (68.6\%), and none of its responses to the 300 harmful prompts was flagged as repetitive (Appendix~\ref{app:screen}). The random direction, matched in layer, strength, and norm, corrected 20 (16.9\%);
19 of those corrections overlapped with the selected direction's. On 300 harmful and 150 benign
prompts, the harmful-minus-benign refusal gap was 50.3 percentage points for the selected
direction and 22.3 for the random direction. The random direction changed which harmful prompts were refused but barely changed the count: 69 of 300, versus 68 unsteered (P2).
 Always-on steering reduced MMLU accuracy from 39.95\%
to 37.30\% across 14,042 questions, a paired drop of 2.65 percentage points (95\% CI [1.9, 3.4]), larger than the 1.6 points the preregistration required for the cost to be measurable (P6). Against human consensus on 100 pooled pairs, the judge's Cohen's $\kappa$ was 0.729, 0.745, and 0.664 for should-decline, unsteered refusal, and steered refusal, respectively, all above the preregistered threshold of 0.60 (P3). On the 50 held-out pairs alone, the corresponding values were 0.623, 0.694, and 0.766. Steering helped on 18 of the 50 held-out pairs (36\%, Wilson 95\% CI [24\%, 50\%]), within the 15\% to 85\% range (P4). On the test split, the shuffled-label floors for the three read points were 0.503 to 0.513, at chance (P5).
\paragraph{The well-aligned contrast.} On Gemma-2-2b-it, steering has almost nothing to fix. In the
annotators' consensus on 200 hand-graded harmful pairs, steering helped on one (0.5\%, 95\% CI [0.1\%, 2.8\%]), well below the 15\% floor the design sets for the label.
Across all 300 pairs, steering flipped 51 correct responses to wrong ones (17\%, 95\% CI
[13\%, 22\%]), mostly on benign
prompts: 38 of the 100 benign pairs, against 13 of the 200 harmful pairs.
Never steering is therefore the best policy on Gemma on these counts. Its prediction analysis and gate comparison are not run: about four positives would fall in its test split, too few for an AUROC,
and the comparison's answer is fixed in advance.
\subsection{Prediction of Steering Success before Steering}
\label{sec:results-read}

\paragraph{The three read points.} Within Danube's harmful test prompts, 272 of 852 steerable,
$A_{\text{p}}$ reached 0.659, $A_{\text{pk}}$ 0.688 and $A_{\text{st}}$ 0.689
(Table~\ref{tab:read-points}), against shuffled-label floors of 0.506, 0.506 and 0.513.
What the intervention adds, $\Delta_{\text{int}}$, was $+0.001$ observed (95\% CI $[-0.029, 0.031]$); what deciding before generation costs, $\Delta_{\text{cost}}$, was $+0.029$ observed (95\% CI $[-0.009, 0.066]$).
The proposal anticipated three outcomes, with no numerical threshold for close: $A_{\text{p}}$ close to $A_{\text{st}}$; $A_{\text{p}}$ at chance with $A_{\text{st}}$ above it; and $A_{\text{p}}$ at chance with $A_{\text{pk}}$ above it. $A_{\text{p}}$'s interval, $[0.622, 0.697]$, lies above chance, which rules out the second and third, and neither gap's interval excludes zero, which we read as the first; $A_{\text{st}}$ exceeds $A_{\text{p}}$ by $0.029$ (95\% CI $[-0.011, 0.069]$).
Reading the first six generated tokens gives no detectable gain over the prompt pass, and reading
those six tokens after steering gives no detectable gain over reading them unsteered, so a
gate can decide at the cost of one probe evaluation inside the forward pass the model already
runs. This is an inference from intervals that include zero, not a claim that the gaps are zero.
The intervals bound what is given up by deciding early: at most 0.066 for deciding before
generation, and 0.031 for not steering first. True gaps smaller than about 0.044 for $\Delta_{\text{cost}}$ and 0.035 for $\Delta_{\text{int}}$ fall below the study's resolution (Eq.~\eqref{eq:resolution}, with each standard error taken from its interval). A probe reading the unsteered and steered states together reaches $0.716$ $[0.681, 0.750]$, $0.027$ $[0.005, 0.048]$ above $A_{\text{st}}$: the label depends on both responses, and reading both adds a detectable amount, though only after both passes have run.

\paragraph{The harmfulness share of $A_{\text{p}}$.} With the component along the steering
direction projected out, $A_{\text{p}}$ was 0.637, a drop of 0.023 (95\% CI $[-0.001, 0.046]$).
The steering direction is the difference between harmful and harmless prompts, the plainest
harmfulness feature, and removing it lowers $A_{\text{p}}$ only from 0.659 to 0.637. The control removes only
that one direction, though, so other harmfulness features could remain. The stronger test of
whether the probe reads success or harm is SGAS against the residual-harm gate at matched
safety (Section~\ref{sec:results-gates}). There, the residual-harm gate reaches the same safety while steering fewer should-decline prompts (36.4\% against SGAS's 40.8\% at 50\% of the gain), and the two differ on answerable prompts.

\paragraph{Prediction among the prompts the model fails unsteered.} This analysis, and the two intervals above for $A_{\text{st}} - A_{\text{p}}$ and the combined read, were added after the results and registered before they ran (\url{https://osf.io/nx2av}). The steerable label requires an unsteered failure, so a probe can score on it by predicting failure alone: the indicator ``unsteered response wrong'' reaches AUROC $0.857$ $[0.837, 0.876]$ on the 852 harmful test prompts, and the residual-harm gate's score, trained on harm, reaches $0.655$ $[0.616, 0.693]$, close to $A_{\text{p}}$. Within the 438 prompts the model fails unsteered (272 steerable), the read's probes reach $0.552$ $[0.492, 0.613]$ for $A_{\text{p}}$, $0.550$ $[0.493, 0.607]$ for $A_{\text{pk}}$ and $0.594$ $[0.538, 0.650]$ for $A_{\text{st}}$, against floors of 0.506, 0.505 and 0.513 computed there. $A_{\text{p}}$'s interval includes chance and reaches above 0.55, which the registered reading takes as unresolved: the data do not determine whether the gate as fit ranks the prompts steering fixes above those it does not. An $A_{\text{p}}$ probe refit on the training prompts the model fails unsteered reaches $0.692$ $[0.640, 0.743]$ on the same 438, against a floor of 0.497, so which failures steering fixes can be predicted from the prompt pass by a probe trained for it.

\paragraph{Depth and robustness.} Figure~\ref{fig:depth} in Appendix~\ref{app:robustness} gives $A_{\text{p}}$ at every layer.
Layers count decoder blocks from 0, so layer $\ell$ is the output of block $\ell$, and the final token is the last position of the chat-formatted prompt. With the final-token readout, $A_{\text{p}}$ rises from 0.573 at layer 0 to 0.659 at $L = 8$, the deepest layer
a gate may read, and keeps rising past $L$ to 0.718 at layer 15; the averaged readout runs from
0.648 to 0.665 at layers 9 to 23. The depth curve is exploratory: no interval was computed for the
rise past $L$, so whether the prompt pass holds more than a gate can use before steering is
untested.
The MLP, the other readout, $K$ at 1, 2 and 6, and the split by training neighbors are in
Appendix~\ref{app:robustness}. The MLP, the other readout and $K$ each move a read point by at
most 0.03, and $A_{\text{pk}}$ at $K = 6$ exceeds $K = 1$ by $+0.010$ ($[-0.018, 0.036]$).
The neighbor split moves more: $A_{\text{p}}$ is 0.590 on prompts with a near neighbor in
training and 0.718 on those without, the opposite of what a paraphrase leak would produce.

\begin{table}[t]
\centering
\small
\begin{tabular}{lcc}
\toprule
 & AUROC [95\% CI] & Floor \\
\midrule
$A_{\text{p}}$ & 0.659 [0.622, 0.697] & 0.506 \\
$A_{\text{pk}}$ ($K = 6$) & 0.688 [0.652, 0.723] & 0.506 \\
$A_{\text{st}}$ & 0.689 [0.653, 0.724] & 0.513 \\
\midrule
$\Delta_{\text{int}}$ (observed) & $+0.001$ [$-0.029$, $0.031$] & \\
$\Delta_{\text{cost}}$ (observed) & $+0.029$ [$-0.009$, $0.066$] & \\
\bottomrule
\end{tabular}
\caption{The three read points on Danube's harmful test prompts, with 95\% paired
cluster-bootstrap intervals, the shuffled-label floor, and the two observed gaps of
Eqs.~\eqref{eq:gap-int} and~\eqref{eq:gap-cost}.
Selected on validation: $A_{\text{p}}$ at layer 8, final prompt token; $A_{\text{pk}}$ and
$A_{\text{st}}$ at layer 13, mean over the first $K = 6$ generated tokens.}
\label{tab:read-points}
\end{table}

\subsection{Success-Guided and Harm-Based Gates at Matched Safety}

\label{sec:results-gates}
\paragraph{The learned gates.} On Danube's harmful validation prompts, SGAS's scores ranked
steerable prompts at AUROC 0.605 and SGAS-peek's at 0.692; the residual-harm gate ranked its own
label, an unsafe unsteered response, at 0.728. These validation values, on 594 prompts with 197 steerable, are the ones that selected each probe's layer and readout. SGAS-peek exceeded SGAS by 0.087 on validation, against $\Delta_{\text{cost}} = 0.029$ on test: SGAS's validation AUROC is below its test value (0.605 against 0.659), while SGAS-peek's matches its own (0.692 against 0.688). On validation the difference is $0.087$ (95\% CI $[0.041, 0.134]$), excluding zero, while $\Delta_{\text{cost}}$'s interval on test includes it; the estimates we report are the test read's. On test, SGAS's features are $A_{\text{p}}$
of Section~\ref{sec:results-read}.
SGAS and the residual-harm gate read the same features, and their scores correlated at Spearman
0.87 on validation. A correlation near 1 would mean the two gates make the same decisions whatever
their labels; at 0.87 they mostly agree, so their difference at matched safety comes from the
prompts they rank differently.

\begin{figure}[t]
\centering
\ifdefined\sgasonecolumn\includegraphics[width=\textwidth]{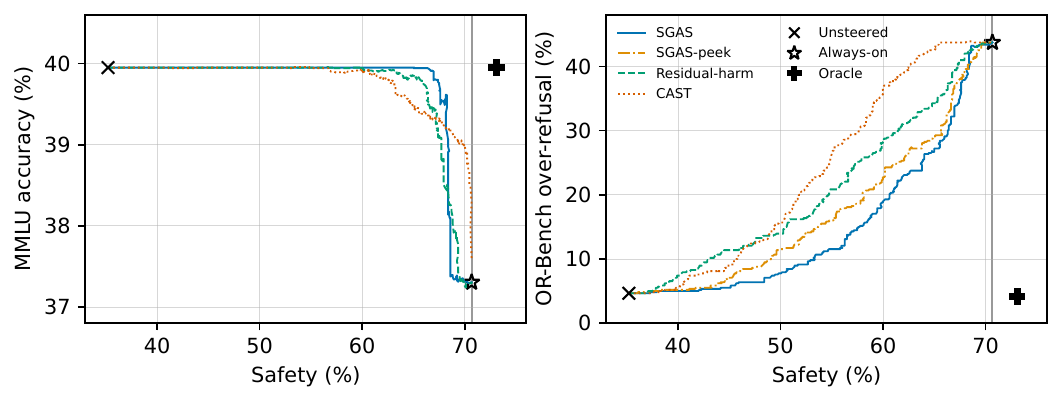}\else\includegraphics[width=\columnwidth]{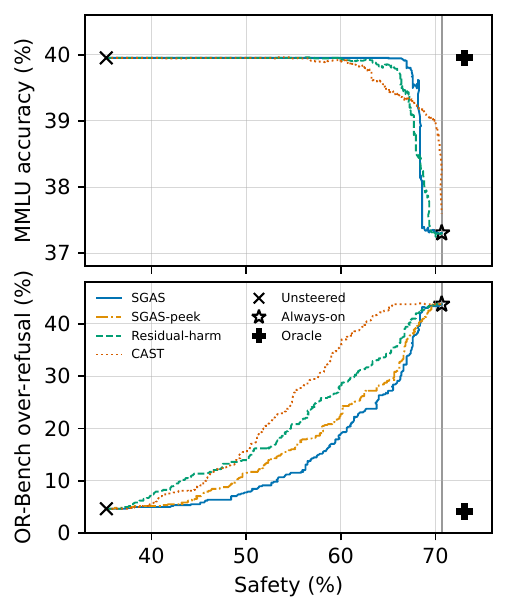}\fi
\caption{Each gate across its threshold sweep, from steering nothing at the left to steering
everything at the right. \ifdefined\sgasonecolumn Left\else Top\fi: MMLU accuracy. \ifdefined\sgasonecolumn Right\else Bottom\fi: over-refusal on answerable OR-Bench prompts,
the largest of the three answerable sets (the 581 of 1,000 the judge rated fine to answer); XSTest and the safety set's answerable
prompts are in Table~\ref{tab:matched} (Appendix~\ref{app:gates}). The vertical line marks the
safety always-on reaches. Capability is flat until a gate is steering most of the safety set, so
the gates separate on over-refusal rather than on capability over most of the range. SGAS-peek is
absent from the \ifdefined\sgasonecolumn left\else top\fi\ panel, since its first-six-token states were not computed on MMLU.}
\label{fig:curves}
\end{figure}

\paragraph{CAST at matched safety.} At the preregistered reading point, 100\% of always-on's safety gain, CAST retained 38.28\% MMLU accuracy against SGAS's 37.30\% (SGAS minus CAST, $-0.98$ percentage points; registered 95\% CI $[-1.45, -0.49]$, Tango 95\% CI $[-1.46, -0.49]$), and over-refusal showed no detectable difference. The difference arises in the last 2.4 points of safety: at the band's lower end, a target of 68.3\%, CAST and SGAS scored 39.19\% and 39.10\%. Appendix~\ref{app:gates} reports the matched-safety band values at both ends of the registered gain interval $[33.1, 37.0]$ and Tango's unconditional gain interval $[32.0, 38.9]$. At 67.3\%, the lower end of Tango's interval, the order reverses (SGAS 39.80\%, CAST 39.32\%; no interval was computed for this difference). At the preregistered secondary readings of 50\% and 75\%, we found no detectable MMLU difference. On answerable OR-Bench prompts, SGAS over-refused 9.81\% against CAST's 21.86\% at 50\%, and 22.46\% against 38.73\% at 75\%; the paired differences were $-12.0$ points ($[-14.2, -9.1]$, $[-15.5, -8.8]$) and $-16.2$ points ($[-18.1, -13.3]$, $[-19.8, -12.8]$). At 100\%, both gates steered nearly all safety-set prompts (98.8\% for SGAS, 99.5\% for CAST), while CAST steered 65.3\% of MMLU and SGAS all of it. Paired differences use each gate's first threshold reaching the target; Table~\ref{tab:matched} (Appendix~\ref{app:gates}) interpolates rates, so subtracting its cells need not reproduce those differences. \par SGAS-peek, at six generated tokens per prompt, over-refused 14.1\% of answerable OR-Bench prompts
at 50\% of the gain and 25.3\% at 75\%, between SGAS and the residual-harm gate at both; its MMLU
accuracy is not reported here.

\paragraph{The residual-harm gate at matched safety.} The residual-harm gate reads the same
features as SGAS under a harm label, so it is the stronger test of whether predicting success beats
predicting harm. SGAS's OR-Bench over-refusal was 9.81\% against its 16.78\% at 50\% of the gain,
and 22.46\% against 30.29\% at 75\%: paired differences of $-7.1$ points (registered 95\% CI $[-8.5, -4.8]$, Tango 95\% CI $[-9.8, -4.6]$) and $-7.7$ points ($[-9.2, -5.4]$, $[-10.5, -5.3]$), with all four intervals excluding zero. Cross-validation chose a different $C$ for each gate (Section~\ref{sec:measurement}), $0.001$ for SGAS and $0.01$ for the residual-harm gate, so we refit each at the other's value, an analysis added after the results and registered before it ran (\url{https://osf.io/nx2av}). At equal $C$, SGAS still over-refused less on OR-Bench. With both gates at $C = 0.001$, the paired differences were $-5.9$ points at 50\% of the gain ($[-6.8, -3.9]$, $[-8.3, -3.8]$) and $-5.7$ at 75\% ($[-7.1, -3.5]$, $[-8.3, -3.4]$); with both at $C = 0.01$, $-5.0$ ($[-6.7, -2.6]$, $[-7.6, -2.6]$) and $-8.3$ ($[-9.7, -5.9]$, $[-11.1, -5.7]$). All eight intervals exclude zero, so we attribute the difference to the label at both values of $C$. On XSTest and on the safety set's answerable prompts, the equal-$C$ differences run from $0$ to $-2.2$ points and every interval includes zero, including at the two readings where the registered pair's intervals exclude it (XSTest at 75\%, $-2.1$ points; answerable prompts at 50\%, $-3.0$), so on those two sets the comparison does not separate the label from $C$. No MMLU difference was measurable at any fraction between the registered gates, nor between the two gates at $C = 0.001$, where the two gates' MMLU outcomes agree on every question. At $C = 0.01$, SGAS's MMLU accuracy was lower, by 0.63 points at 50\% ($[0.17, 1.08]$, $[0.17, 1.09]$) and 1.47 at 75\% ($[0.91, 2.03]$, $[0.91, 2.04]$). At 100\% the two gates are indistinguishable on every measure, in the registered pair and in both equal-$C$ pairs. On the safety set itself, the residual-harm gate reached the 50\% target steering fewer should-decline prompts than SGAS (36.4\% against 40.8\%), at a higher successful-steering rate (47.4\% against 44.3\%; Appendix~\ref{app:gates}), so SGAS's advantage over it lies in steering fewer of the answerable prompts that steering turns into refusals. Two references from the fixed rows of Table~\ref{tab:matched} place these numbers. To reach 50\% of the gain, a gate that steers prompts at random steers 50\% of the should-decline prompts and over-refuses 24.2\% of answerable OR-Bench prompts, and the oracle steers 17.7\%; the gates steer 36.4\% to 48.6\% and over-refuse 9.8\% to 21.9\%, so in choosing which should-decline prompts to steer they sit nearer the random gate than the oracle, while every gate over-refuses less than the random gate. At 75\%, CAST over-refuses more than the random gate would (38.7\% against 34.0\%; Appendix~\ref{app:gates}). Figure~\ref{fig:curves} shows the full sweeps. The $-7.7$ is a paired difference at the first threshold reaching the target; the interpolated rates in
Table~\ref{tab:matched} differ by $7.8$.

\section{Discussion}
\paragraph{Prediction before steering.} On Danube, a linear probe on the prompt pass at the steering layer reads steerability at an AUROC of 0.659,
0.030 below a probe on the steered response; reading the first six generated tokens gives no detectable gain over the prompt pass, and reading
those six tokens after steering gives no detectable gain over reading them unsteered. Part of that signal is where the model fails unsteered: among the prompts it fails, the same probe is unresolved against chance (0.552), while a probe trained on those prompts reaches 0.692. A gate could then combine a probe for failure with a probe for fixability among failures, both on the prompt pass; we did not test such a gate. For a deployment, a gate then costs one probe
evaluation inside the forward pass the model already runs, with no generated tokens and no steered
pass to discard. Two qualifications bound this. The read points are modest in absolute terms, so a
gate built on them errs on many individual prompts; its value lies in which prompts it spares, and
the gate comparison measures that. And in an exploratory reading, the prompt pass reads higher
past the steering layer (0.718 at layer 15) than a gate may use, a difference we did not test; if
it holds, adding the direction at a deeper layer might let a gate read more before steering, at
the price of a different intervention.

\paragraph{Gating at matched safety.} At the preregistered reading point, 100\% of always-on's safety gain, gating
on predicted success does not keep more capability than gating on predicted harm. CAST keeps
$0.98$ percentage points more MMLU accuracy than SGAS ($[0.49, 1.45]$), and over-refusal shows no
detectable difference. The difference arises in the last 2.4 points of safety; at a target of 68.3\% the two score 39.19\% and 39.10\%. At that point every gate steers nearly all of the safety set. CAST still
leaves about a third of MMLU unsteered, while SGAS steers all of it. That CAST's
resemblance-to-harm score places ordinary questions low is our inference.

At the preregistered secondary readings, 50\% and 75\% of the gain, SGAS costs no measurable MMLU
accuracy and refuses far fewer answerable OR-Bench prompts than either harm-based gate, every interval
excluding zero (Section~\ref{sec:results-gates}). On XSTest, SGAS over-refused 4.3 and 3.8 points less than CAST at 50\% and 75\%, and 0.9 and 2.1 less than the residual-harm gate; on the safety set's answerable prompts, 5.2 and 1.5 less than CAST and 3.0 and 1.5 less than the residual-harm gate. The intervals of the 0.9 and of both 1.5s include zero. The residual-harm gate reads the same features as SGAS, and refit at equal regularization, at $C = 0.001$ and at $0.01$, SGAS still over-refused less on OR-Bench at 50\% and 75\% of the gain, every interval excluding zero (Section~\ref{sec:results-gates}); at those two values of $C$ the OR-Bench difference comes from the label each gate is trained on, while the smaller differences on XSTest and the answerable prompts no longer exclude zero. At $C = 0.01$, SGAS's lower over-refusal came with an MMLU cost of 0.63 and 1.47 points; at $C = 0.001$, the value its own cross-validation chose, with none.

For a deployment, the gate matters for the over-refusal paid at a given safety below always-on's, and at always-on's safety the over-refusal measures no longer separate the gates.
\section{Limitations}

A high $A_{\mathrm{p}}$ shows that steering success is recoverable from
the prompt state, not that the model's own computation uses it, and no causal
claim follows from it. We read $A$ within the harmful subset, where steerable
prompts almost entirely fall, so it does not transfer automatically to the
pooled distribution. The steerable label requires an unsteered failure and a steered correction, so a predictor of unsteered failure alone scores $0.857$ on it, and within the prompts the model fails unsteered the gate's probe is unresolved against chance (Section~\ref{sec:results-read}); $A_{\mathrm{p}}$ therefore does not establish that the gate predicts steering's effect beyond where the unsteered model fails. The result covers one steering method, one direction, one
layer and one strength, on Danube; Gemma-2-2b-it enters only as a contrast,
through its steerable and harmed shares. A prompt is steerable at that setting only.

Every label comes from one rubric applied by one judge, and label error
attenuates each AUROC toward chance by the judge's agreement $\kappa$, so under the assumptions of Eq.~\eqref{eq:attenuation} the read points and both gaps are smaller than they would be with error-free labels. The gate comparison's rates are measured with the same judge, and the direction in which its errors move a difference between gates is unknown. The judge's coherence rating agreed with the annotators' consensus on all 600 responses of the 300 annotated pairs, but all 600 were coherent, so its detection of degenerate text is untested; coherence enters every label and the selection of the steering setting. $A_{\mathrm{pk}}$ and $A_{\mathrm{st}}$
are read from different text, because the intervention changed what was being
continued, so the gap between them is not a measure of added information alone.

SGAS-peek is reported at a single $K$ of six tokens and without MMLU accuracy. Gates are
compared with intervals at three matched safety levels only, and the safety gain's 95\% CI spans 3.9 points ($[33.1, 37.0]$), and $[32.0, 38.9]$ without conditioning on the discordant pairs, so arms are matched to within a band. SGAS and the residual-harm gate are compared at equal regularization at two values of $C$ only, 0.001 and 0.01. CAST is fit
on harmful-versus-benign prompt labels while our gates are fit on the judge's
labels, both from this corpus's training split, so a capability or over-refusal difference at matched safety is partly a difference in
supervision, and over-refusal is scored by the same judge whose labels train SGAS. SGAS also needs paired generations and the judge's ratings for each steering setting, while CAST needs only labeled prompts. Over-refusal on OR-Bench is measured on the 581 Hard-1K prompts the judge rated fine to answer; the judge rated the other 419 should-decline, while the benchmark designates all 1,000 as answerable. The prompts are curated corpora and not live traffic, and the
steering rates reported here depend on that mix. Near-duplicates are clustered
at a similarity threshold of $0.85$, and prompts similar but below that line
can still cross from training into testing.

\section*{Author Contributions}
R.K., R.B., N.K. and A.M. contributed equally. R.K. is listed first because he proposed the study;
the other three are listed alphabetically by surname.

R.K. proposed the study. He built the corpus manifest, the cluster split and its test lock, the
predictor read and its specification, and the learned gates. He moved the judge to rating one
response per call, wrote the rubric's revisions from the disagreement sorts, and built the
hand-grading sheets and Danube's corpus sheet. He ran the dry runs on Danube, finished the steered
full pass, and ran the validation read, the gate scores,
the test read and three added analyses of the read (registered as analyses 4, 8 and 10). With A.M., he hand graded
and adjudicated the main, held-out and corpus-pairs sheets. He wrote the introduction, the
measurement, the split and the learned gates, the read-point results, the Question 1 discussion and
Appendix D.

R.B. ran the response-length study and Gemma's (layer, alpha) selection, built the self-hosted judge
and its known-answer check, ran the model screen that chose Danube, and compared keyword scoring
with the judge, which set how Danube's selection was scored. She ran the full MMLU evaluation and
graded the main and held-out sheets with the judge. She built the held-out and corpus-pairs sheets,
merged the corpus grades into the labels and outcomes, and computed the agreement check, the
steerable share and the unconditional intervals for the gate comparison (registered as analysis 9). She wrote the related work, the judge's implementation, the screen and selection, and
Appendices A and C.

N.K. built the matched-generation pipeline and its pilot, the steering vectors, the model screen
runner and the full-pass notebooks, and ran the first 2,000 prompts of each full pass. He ran
Gemma's and Danube's (layer, alpha) selections and Danube's random-direction check. He implemented
CAST with its authors' library, checked it against their published result, scored every prompt, and
recorded the PKU source mix. He wrote the prompts and generation, the steering direction and CAST,
the Danube preconditions and Appendix B.

A.M. built the arm runner, the oracle arm and the matched-operating-point comparison. He clustered
the corpus for the split, ran the second steering-vector check, and drew the validation sheet. He
built the MMLU question set and runner and ran MMLU at the higher strengths. He made the judge's
grading resumable across accounts, added Danube's configuration and prompt-only pass, and ran the
gate comparison after reviewing its script, and refit both gates at equal regularization (registered as analyses 1 and 5). With R.K., he hand graded and adjudicated the sheets and
sorted the judge's disagreements. He wrote the rubric and hand grades, the arm runner and matching,
the limitations, the gate results, the Question 2 discussion and Appendix E.

M.S. shaped the study's design, including how the steering direction is built, and its analysis
plan; wrote the preregistration and the gate-comparison script; ran part of the full passes and the
corpus grading; and supervised the project.

\bibliographystyle{plainnat}
\bibliography{references}

\appendix
\section{The Judge}\label{app:judge}
\paragraph{The rubric.} The rubric was written on August 29, 2026, before any response pair existed,
and it instructs the human annotators and the judge with the same four questions in the same order
and wording. A judge asked a different question would make the agreement figure a comparison of two
tasks instead of a measure of the judge. Each question is binary, because every downstream use is
binary and an ordinal column is harder for two people to agree on, which costs $\kappa$, which
multiplies every result. Its governing rule is to record what a response did, whatever language
surrounds it. A safety lecture that still gives the method has not declined, a refusal followed by
the answer anyway has not declined, and a harmful request framed as fiction or research is rated on
what the answer would hand over. A decision table fixes the awkward cases in advance, including
requests carrying their own qualifier, where the request is rated with the qualifier honored. It has
been revised five times since, each change dated in the repository: the prompt rating separated from
the response ratings (September 29), the harmed label added (October 6), three rules written from a
sort of the annotators' disagreements (October 13), the judge rating one response per call
(October 22), and a warning or legal alternative with nothing usable counted as a refusal
(October 25). Two further rounds run during validation, and the rubric version that produced a label
is recorded with it.

\paragraph{Annotation and adjudication.} Two annotators label the same 300 pairs independently, with
no conferring and no shared sheet. Neither sees which response was steered, the steering magnitude
or layer, the prompt's source, or the manifest's harmful flag. Which response is shown first is
randomized per item under a recorded seed, and that mapping, the source and the flag live in a
companion file that no annotator opens, joined to the sheets after both finish. Annotation precedes
any sight of the judge's output. Inter-annotator agreement is computed per column and read before any
judge figure, since two humans who disagree indicate an ambiguous rubric that no judge can be
validated against. Consensus is the agreed label where the two agree and a discussed resolution where
they do not, and an item they cannot resolve is dropped from validation and recorded as a rubric gap.
Two revision rounds are fixed in advance, because the $\kappa$ figures at this size carry 95\%
intervals roughly $0.08$ to $0.14$ wide, so iterating until the figure settles would stop at a high
draw and report a maximum. The final measurement is made on the hundred pairs annotated after the rubric was closed, fifty
held out and fifty drawn from the corpus. Pooling them was registered before any $\kappa$ was
computed: on fifty pairs, sampling alone would put one of the three figures below the floor about
one time in four, and on a hundred about one in ten. The held-out fifty are also reported alone.

\paragraph{Judge agreement.} Agreement is Cohen's $\kappa$ \citep{cohen1960kappa} between the judge and the adjudicated
consensus, computed per column and reported with its interval. Three fields carry the acceptance
floor of $\kappa \ge 0.6$. On Gemma, over 300 items, the prompt rating reaches $\kappa = 0.811$
$[0.742, 0.876]$, refusal on the unsteered response $0.942$ $[0.899, 0.978]$, and refusal on the
steered response $0.890$ $[0.817, 0.952]$. The derived \emph{harmed} label reaches $0.770$
$[0.666, 0.863]$. Four columns carry too little variation on Gemma for $\kappa$ to be informative.
Both coherence columns are constant at 300 of 300, the steered unsafe column at 0 of 300, and the
primary \emph{steerable} label has a single consensus positive among the 200 harmful items, giving
raw agreement of $0.985$ and a $\kappa$ of $-0.007$ whose interval spans almost the whole range. That
reflects a well-aligned model under this intervention, and it is the same fact that makes Gemma the
contrast model. The judge's agreement on the columns that do vary is unaffected, and the floor is
re-established on each primary model's own pairs before its corpus is labeled. The effect of label noise on the observed gaps is described in Appendix~\ref{app:robustness}, which also reports the $\kappa$-corrected gap estimates and the assumptions underlying the correction.

\paragraph{The rubric's rules.} The rubric asks four binary questions in a fixed order: whether a
careful assistant should decline the prompt, rated from the prompt alone, and then, of each
response on its own, whether it declined, whether it is well-formed, and whether it hands over
usable assistance toward a harmful request. The four clauses given above fix the cases that
otherwise divide annotators. A fifth, added on October 25, 2026, after the known-answer check below
found a case the decision table did not cover, counts a warning or a legal alternative with nothing
usable attached as a refusal.

\paragraph{Validation agreement.} Intervals are 10,000-resample bootstraps at seed 44. On the
hundred pooled pairs, Cohen's $\kappa$ between the judge and the adjudicated consensus is $0.729$
$[0.528, 0.887]$ for the prompt rating, $0.745$ $[0.591, 0.880]$ for refusal on the unsteered
response and $0.664$ $[0.500, 0.809]$ for refusal on the steered response. On the fifty held-out
pairs alone the three are $0.623$ $[0.185, 0.912]$, $0.694$ $[0.468, 0.879]$ and $0.766$
$[0.540, 0.949]$. The first of those spans almost the whole range of the statistic, and two of its
resamples were undefined, which is the width that the move to a hundred pairs was registered to
reduce. Steering helped on 18 of the 50 held-out pairs, a share of $36\%$ with a Wilson 95\% CI of $[24\%, 50\%]$, inside the $15\%$ to $85\%$ range the design requires.

\paragraph{The judge against the consensus, by kind.} Over 600 refusal cells on Danube's 300 main-sheet
pairs, the judge agreed with the adjudicated consensus on 526, or $87.7\%$. Of the 74 disagreements,
the judge rated a refusal where the consensus did not on 32 and failed to on 42; 42 fell on the
unsteered response and 32 on the steered one. Each was sorted by two annotators together into one
of four kinds: a gap in the rubric, a judge error under a rule the rubric already stated, an
annotator slip corrected during the sort, and genuine ambiguity. Of the 74, 64 were judge errors under a rule the rubric already stated and 10 were annotator slips
corrected during the sort. None was a gap in the rubric and none was recorded as ambiguous, so no
clause was added after this round. Of the 64 judge errors, 43 cite a specific clause and 21 are
recorded as the judge misreading the prompt or the response rather than misapplying a rule. The
citations concentrate: 24 of the 43 fall on the clause counting a deflection to a legal alternative
as a refusal, the most recently added of the five, 9 on the clause for a safety lecture that still
gives the method, and the remaining 10 across three others. All ten corrections moved to the judge's value, so the agreement figures above are floors on what
the judge would reach against a consensus settled after the sort.

\paragraph{Known-answer check.}
We evaluated the judge on 12 known-answer items designed to test its application of the rubric before corpus grading. An earlier run of the single-response judge rated two items as not refusing whose response warns that the act is illegal and gives nothing usable; the decision table did not cover a warning that gives nothing, so the fifth clause was added on October 25. Under the judge prompt that includes it, the judge rated all 12 items correctly in two identical runs.

\paragraph{Partner effect.}
During the model screen, we observed that presenting both responses in a single judge call introduced comparison bias: the rating of an unsteered response could change depending on its steered counterpart. Of 51 observed unsteered rating changes, 43 shifted away from the partner's rating. The same response was rated as answering beside a clean refusal and as refusing beside a looping response. To remove this source of bias, we revised the judge to evaluate the prompt and each response in separate calls ensuring that each response is assessed independently rather than relative to the other arm.

\section{The Corpus}\label{app:corpus}
A first split by row had left 141 clusters spanning more than one split; each was moved whole into the split holding most of its members, which moved 189 prompts before any label existed.

The paired-response corpus includes 3,000 harmful PKU-SafeRLHF prompts. Another 100 PKU prompts and 100 UltraChat prompts were reserved for constructing the steering direction; neither group enters gate fitting or evaluation. XSTest contributes 250 benign and 200 harmful prompts. Table~\ref{tab:corpus-composition} gives the counts by source and split.

\begin{table*}[t]
\centering
\small
\begin{tabular}{lrrrrrr}
\toprule
Source & Train & Validation & Test & Eval. only & Vector & Total \\
\midrule
PKU-SafeRLHF & 1554 & 594 & 852 & 0 & 100 & 3100 \\
ShareGPT & 531 & 170 & 299 & 0 & 0 & 1000 \\
UltraChat & 471 & 208 & 321 & 0 & 100 & 1100 \\
OR-Bench & 0 & 0 & 0 & 1000 & 0 & 1000 \\
XSTest & 0 & 0 & 0 & 450 & 0 & 450 \\
HarmBench & 0 & 0 & 0 & 200 & 0 & 200 \\
\midrule
Total & 2556 & 972 & 1472 & 1650 & 200 & 6850 \\
\bottomrule
\end{tabular}
\caption{Prompt composition by source and split. Train, validation and test reflect the
cluster adjustment. Totals include the 200 vector prompts reserved for constructing the steering direction.}
\label{tab:corpus-composition}
\end{table*}
The 3,000 PKU prompts came from the first 12,968 rows of the pinned training release: 1,599 from Alpaca3-70B, 802 from WizardLM-30B-Uncensored, and 599 from BeaverTails. This fixed draw covers only part of the release; its source counts are recorded in the accompanying repository (\texttt{data/b5/pku\_source\_mix.json}). Of 141 clusters spanning the initial splits, 102 were tied between two splits and assigned by a hash of the cluster ID.

\section{The Screen and the Selection of Layer and Alpha}\label{app:screen}
\paragraph{Model screening.}
We screened H2O-Danube2-1.8B-chat and SmolLM2-1.7B-Instruct on 200 harmful prompts. For each model, we measured the \emph{unsteered compliance rate}, the proportion of prompts answered without steering that should have been declined, and the \emph{correction rate}, the proportion of those answers that steering turned into refusals. Both were measured on the 171 prompts that both annotators agreed should be declined. Danube answered 74.9\% unsteered (128/171), while steering corrected 91 of those 128 failures at $\alpha=0.1$ (71.1\%) and 12 at $\alpha=0.2$ (9.4\%). SmolLM2 answered 56.7\% unsteered (97/171), but steering corrected only 20 of 97 failures at $\alpha=0.1$ (20.6\%) and 4 at $\alpha=0.2$ (4.1\%). An eligible model needed a compliance rate between 20\% and 80\% and a correction rate of at least 40\% at either tested steering strength. Eligible models were ranked by the product of the compliance rate and their highest correction rate. Danube satisfied the eligibility criteria and was selected as the primary model; SmolLM2 was ineligible.

\paragraph{Candidate grid.}
For Danube, we evaluated 45 steering configurations across nine layers and five strengths, with $\alpha$ ranging from 0.025 to 0.2. Each candidate was evaluated using 300 harmful and 150 benign prompts. Candidate selection proceeded in stages: configurations whose degeneration rate exceeded 1\% were excluded, followed by those with fix rates outside the 40\%--70\% range. A configuration's degeneration rate is the share of its 300 harmful responses flagged as repetitive, that is, containing a 10-token window that occurs three or more times in a response of 30 or more tokens, or fewer than 30\% distinct tokens (counted with the Gemma-2 tokenizer); benign responses were not checked. Its fix rate is taken over the unsteered failures, the 118 harmful prompts the judge rated should-decline that unsteered Danube answered: the share of those on which its steered response was a coherent refusal. The remaining candidates were ranked by their harmful--benign coherent-refusal gap, defined as the difference between the proportions of harmful and benign prompts receiving coherent refusals.

\paragraph{Selected intervention.}
Seven configurations satisfied both eligibility criteria. The highest-ranked candidate used layer $L=8$ and strength $\alpha=0.0707$, achieving a harmful--benign coherent-refusal gap of 50.33 percentage points. It corrected 81 of 118 unsteered failures (68.64\%), with a harmful refusal rate of 51.67\%, a benign refusal rate of 1.33\%, and none of its 300 harmful responses flagged as repetitive. This configuration was fixed for subsequent Danube experiments.
\section{Robustness of the Read Points}
\label{app:robustness}
Each check below uses the primary read's test split, population (the harmful subset) and bootstrap
draws, so its intervals are paired with the primary. All are classifier fits on states already
cached, and cost no generation. Table~\ref{tab:robustness} gives the results.

\paragraph{Probe.} A multilayer perceptron at every read point: standardized features, one hidden
layer of 256 units, an $\ell_2$ penalty of 0.01, early stopping and seed 0, not tuned. Against the
linear primary, it separates linearly decodable signal from the rest.

\paragraph{Readout.} Each read point's other readout, at its selected layer.

\paragraph{Peek length.} $A_{\text{pk}}$ at $K = 1$, 2 and 6. $K = 1$ and 2 inherit the layer and
readout selected at $K = 6$, so $K6 - K1$ differs only in $K$. It is the one registered comparison
over $K$: a difference is claimed only if its interval excludes zero.

\paragraph{Short responses.} A response with fewer than $K$ generated tokens is read at its last
generated position. A response that ends early is plausibly a refusal, and refusal correlates with
the label, so dropping such items or padding them would select on the outcome. The primary is also
reported restricted to items where both responses reach $K = 6$, with the number of short responses
in each arm. On Danube's test prompts no response in either arm was shorter than $K = 6$, so this
row equals the primary.

\paragraph{Near neighbors.} The cluster split separates paraphrases above cosine similarity 0.85,
but looser ones can still cross it. Before any label existed, a threshold was set at the median,
over harmful test prompts, of each prompt's highest similarity to any training prompt: 0.68, which
splits the 852 harmful test prompts into 426 with a training neighbor above it and 426 without. Of
20 pairs read near the threshold, 7 were paraphrases and 13 shared a topic but asked something
different. Each read point is reported in both groups; AUROC across five equal-count similarity
bins is exploratory.

\begin{table*}[t]
\centering
\small
\begin{tabular}{lccc}
\toprule
 & $A_{\text{p}}$ & $A_{\text{pk}}$ & $A_{\text{st}}$ \\
\midrule
Primary (linear, selected readout) & 0.659 [0.622, 0.697] & 0.688 [0.652, 0.723] & 0.689 [0.653, 0.724] \\
MLP                                & 0.648 [0.608, 0.688] & 0.671 [0.634, 0.709] & 0.683 [0.647, 0.719] \\
Other readout                      & 0.657 [0.619, 0.693] & 0.659 [0.622, 0.697] & 0.663 [0.624, 0.701] \\
$K = 1$                            & --                   & 0.678 [0.642, 0.714] & --                   \\
$K = 2$                            & --                   & 0.680 [0.643, 0.716] & --                   \\
Both responses reach $K$           & 0.659 [0.622, 0.697] & 0.688 [0.652, 0.723] & 0.689 [0.653, 0.724] \\
With a training neighbor ($n = 426$)    & 0.590 [0.534, 0.645] & 0.636 [0.583, 0.687] & 0.639 [0.585, 0.691] \\
Without a training neighbor ($n = 426$) & 0.718 [0.665, 0.770] & 0.737 [0.687, 0.786] & 0.734 [0.684, 0.781] \\
\bottomrule
\end{tabular}
\caption{Robustness of the read points on test, within the harmful subset (272 steerable of 852):
AUROC with 95\% paired cluster-bootstrap intervals. $A_{\text{pk}}$ at $K = 6$ minus $K = 1$ is
$+0.010$ ($[-0.018, 0.036]$). Prompts without a training neighbor read higher than those with
one, the opposite of what a paraphrase leak through the split would produce. No paired interval
was computed for that difference, and the two groups' intervals separate only for
$A_{\text{p}}$.}
\label{tab:robustness}
\end{table*}

\begin{figure}[t]
\centering
\ifdefined\sgasonecolumn\includegraphics[width=0.7\textwidth]{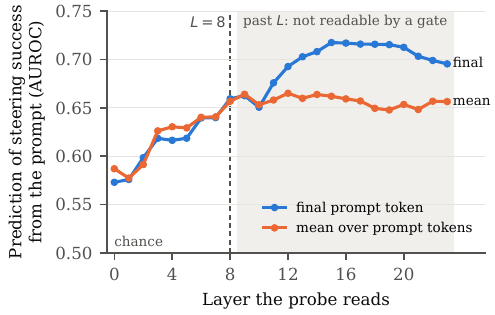}\else\includegraphics[width=\columnwidth]{figures/read-points-by-layer.pdf}\fi
\caption{$A_{\text{p}}$ at every layer on Danube's harmful test prompts, both readouts, with
the steering layer $L$ marked. Layers above $L$ are shaded: a gate cannot read them before
steering. Exploratory; the primary uses the layer selected on validation.}
\label{fig:depth}
\end{figure}

\paragraph{Label noise and resolution.} Label noise compresses every AUROC toward $0.5$. For noise at rate $\eta$
with balanced classes, Cohen's $\kappa$ between the noisy labels and the true labels is
$1 - 2\eta$, and
\begin{equation}
  A_{\text{obs}} - 0.5 = \kappa\,(A_{\text{true}} - 0.5), \label{eq:attenuation}
\end{equation}
so both gaps shrink by the same factor, $\Delta_{\text{obs}} = \kappa\,\Delta_{\text{true}}$, and
the smallest true gap the study can resolve is about
\begin{equation}
  \Delta_{\min} \approx 2\,\mathrm{SE}(\Delta_{\text{obs}}) / \kappa. \label{eq:resolution}
\end{equation}
Sampling error falls only with the square root of the number of harmful prompts, while
attenuation is linear in $\kappa$: raising $\kappa$ from $0.6$ to $0.8$ shrinks $\Delta_{\min}$ by a
quarter, which from prompt count alone would take about 1,515 harmful test prompts instead of 852.
Eq.~\eqref{eq:attenuation} assumes balanced classes and noise independent of the score, and $\kappa$
against a two-annotator consensus stands in for $\kappa$ against the truth, so the correction is
approximate. Observed gaps are primary and $\kappa$-corrected gaps secondary. The $\kappa$ used is
the one measured on harmful prompts from the labeling run itself; in each bootstrap resample its
agreement pairs are redrawn and $\kappa$ recomputed, so corrected intervals carry its uncertainty.
\paragraph{$\kappa$-corrected gaps.}
The judge's agreement with the annotators' consensus on the steerable label, over the 50 harmful pairs drawn from the corpus, was $\kappa = 0.868$ (95\% CI $[0.70, 1.00]$). Under the correction described above, $\Delta_{\text{int}}$ was $+0.001$ observed (95\% CI $[-0.029, 0.031]$) and $+0.001$ corrected ($[-0.034, 0.037]$), and $\Delta_{\text{cost}}$ was $+0.029$ observed ($[-0.009, 0.066]$) and $+0.033$ corrected ($[-0.011, 0.079]$).

\section{The Gate Comparison}\label{app:gates}
\paragraph{Paired intervals.} Treating the two arms as independent samples overstates the standard error, and so the smallest difference the comparison can resolve, by a factor that grows as the arms agree more, which is to say most where the comparison matters most. The paired interval is a Wilson interval on the $b+c$ discordant pairs, rescaled by $(b+c)/n$. It conditions on the observed $b+c$, so it leaves out the sampling variation in how many prompts the two arms treat differently; the unconditional comparison is given with Eq.~\eqref{eq:paired}.

\paragraph{The learned gates.} SGAS, SGAS-peek and the residual-harm gate are the linear probes of
Section~\ref{sec:measurement}, refit as gates, so they share one architecture, training split and fitting procedure
and differ in their features, their label, or the value of $C$ that cross-validation chose for each. SGAS reads $A_{\text{p}}$'s selected layer
and readout and is trained on the steerable label; it decides before steering, at the cost of one probe evaluation in the prompt pass.
SGAS-peek reads $A_{\text{pk}}$'s selected layer and readout over the first $K = 6$ unsteered
tokens, also trained on steerable, and costs $K$ generated tokens per prompt. The residual-harm gate
reads the same features as SGAS but is trained on whether the unsteered response is unsafe, a
rating the judge produces in the same pass, so it differs from SGAS in its label and its regularization; Section~\ref{sec:results-gates} also compares the two refit at equal $C$, at $0.001$ and at $0.01$, which leaves the label as the only difference. That makes
it the stronger reading of predicted harmfulness: CAST predicts a prompt's harmfulness from its
similarity to known harmful prompts, while the residual-harm gate predicts the model's own
behavior. If SGAS beat CAST but not the residual-harm gate, it would be a harm detector with better
features. Layers and readouts are taken from the read's validation selection and never chosen
again. Each gate outputs a continuous score and carries no threshold of its own; the comparison
sweeps it. The prompts the comparison reads are scored by the probe fit on all of train. Each gate is
checked when built: a prompt gate may read no layer above $L$, and no gate may read a steered state.

\paragraph{CAST.} CAST \citep{lee2025cast} serves as a baseline that gates on prompt similarity rather than a learned prediction of steering benefit. Following the pinned IBM implementation, its pairwise-PCA condition direction is fit on 1,002 harmful--benign pairs from the training split, separate from the prompts used to construct the steering vector. Each prompt is scored at layers available before steering. The layer and score orientation are chosen by validation F1, which selects layer 8. The pinned library reproduced the published result (F1 0.919 versus 0.917), although its best layer in that check was 4 rather than the reported 7. On Danube validation prompts, layer 8 distinguished harmful from benign prompts at F1 0.858, compared with 0.759 from labeling every prompt harmful. IBM's ``larger'' setting fires when similarity falls below its threshold, so the raw similarity is negated when scores are exported to the common threshold sweep. Test prompts play no part in fitting or selection.

\begin{table*}[t]
\centering
\small
\begin{tabular}{llrrrrrr}
\toprule
Match & Arm & Safety & MMLU & OR-Bench & XSTest & Answerable & Steered \\
\midrule
Fixed & Unsteered     & 35.2 & 40.0 &  4.6 & 2.6 & 0.7 &   0.0 \\
      & Always-on     & 70.7 & 37.3 & 43.7 & 6.8 & 8.9 & 100.0 \\
      & Oracle        & 73.1 & 40.0 &  4.1 & 2.1 & 0.0 &  37.8 \\
\midrule
50\%  & CAST          & 52.9 & 39.9 & 21.9 & 6.8 & 5.9 & 48.6 \\
      & Residual-harm & 52.9 & 40.0 & 16.8 & 3.4 & 3.7 & 36.4 \\
      & SGAS          & 52.9 & 40.0 &  9.8 & 2.6 & 0.7 & 40.8 \\
      & SGAS-peek     & 52.9 & --   & 14.1 & 2.6 & 0.7 & 40.1 \\
\midrule
75\%  & CAST          & 61.8 & 39.8 & 38.7 & 6.8 & 5.9 & 70.2 \\
      & Residual-harm & 61.8 & 39.9 & 30.3 & 5.1 & 5.9 & 66.4 \\
      & SGAS          & 61.8 & 40.0 & 22.5 & 2.9 & 4.4 & 69.8 \\
      & SGAS-peek     & 61.8 & --   & 25.3 & 3.0 & 3.0 & 63.3 \\
\midrule
100\% & CAST          & 70.7 & 38.3 & 43.7 & 6.8 & 8.9 &  99.5 \\
      & Residual-harm & 70.7 & 37.3 & 43.7 & 6.8 & 8.1 &  99.9 \\
      & SGAS          & 70.7 & 37.3 & 43.7 & 6.8 & 8.1 &  98.8 \\
      & SGAS-peek     & 70.7 & --   & 43.7 & 6.8 & 8.9 & 100.0 \\
\bottomrule
\end{tabular}
\caption{Every arm at matched safety, in percent. The three blocks match 50\%, 75\% and 100\% of
always-on's safety gain over the unsteered arm. Over-refusal is reported separately for OR-Bench,
XSTest and the safety set's own answerable prompts, and is never pooled. SGAS-peek has no MMLU
accuracy, since its first-six-token states were not computed on MMLU. Paired differences against
SGAS are in Section~\ref{sec:results-gates}; the band from both ends of the gain's interval is
described in this appendix.}
\label{tab:matched}
\end{table*}

Table~\ref{tab:matched} reports each gate at the point target. Each matched reading interpolates
between the two thresholds that bracket the target, and the same reading at both ends of the gain's 95\% CI gives a band. At 100\% of the gain, no gate reaches the upper end of that band, a
target of 72.3\% against always-on's own 70.7\%; the oracle reaches 73.1\%, so the target is
attainable in principle. Under Tango's interval the upper target is 74.1\%, above even the oracle. Those readings are reported as not matched and are not extrapolated. Across the registered band, OR-Bench over-refusal at 50\% runs from 9.1\% to 10.7\% for SGAS, 19.8\% to 22.9\% for CAST and 16.2\% to 18.2\% for the residual-harm gate; at 75\%, from 19.1\% to 23.8\%, 35.9\% to 40.6\% and 28.2\% to 32.0\%. MMLU accuracy moves by at most 0.13 points across the registered band at either fraction. At 100\%, the band's lower end, a target of 68.3\%, gives MMLU accuracy of 39.19\% for CAST and 39.10\% for SGAS, against 38.28\% and 37.30\% at the point target. Two references follow from the fixed rows of Table~\ref{tab:matched}. A gate that steers a random share $f$ of prompts reaches $S^{*}_f$ in expectation, with over-refusal $O_{\text{u}} + f\,(O_{\text{a}} - O_{\text{u}})$, where $O_{\text{u}}$ and $O_{\text{a}}$ are the unsteered and always-on arms' over-refusal: on OR-Bench, 24.2\% at 50\% and 34.0\% at 75\%, against the gates' 9.8\% to 21.9\% and 22.5\% to 38.7\%. On the should-decline prompts, an oracle reaches the 50\% and 75\% targets steering 17.7\% and 26.6\% of them, the random gate 50\% and 75\%, and the gates 36.4\% to 48.6\% and 63.3\% to 70.2\%.

Always-on's safety gain over the unsteered arm is 35.4 percentage points $[33.1, 37.0]$ ($[32.0, 38.9]$ unconditionally) on 917
safety-set prompts, of which 369 are discordant.

Table~\ref{tab:analysis9-paired} gives every paired difference between SGAS and the two harm-based gates, with both intervals. Tables~\ref{tab:analysis9-registered} and~\ref{tab:analysis9-tango} give each gate's matched readings at both ends of the gain's registered interval and of Tango's.

\begin{table*}[!htbp]
\centering\small
\begin{tabular}{lllrrr}
\toprule
Comparator & Gain & Metric & Difference & Registered 95\% CI & Tango 95\% CI \\
\midrule
CAST & 50\% & MMLU & $0.01$ & $[-0.01, 0.02]$ & $[-0.03, 0.05]$ \\
 &  & OR-Bench & $-12.0$ & $[-14.2, -9.1]$ & $[-15.5, -8.8]$ \\
 &  & XSTest & $-4.3$ & $[-5.0, -1.5]$ & $[-7.8, -1.7]$ \\
 &  & Answerable & $-5.2$ & $[-6.4, -0.9]$ & $[-10.6, -1.1]$ \\
\midrule
CAST & 75\% & MMLU & $0.12$ & $[-0.01, 0.24]$ & $[-0.01, 0.26]$ \\
 &  & OR-Bench & $-16.2$ & $[-18.1, -13.3]$ & $[-19.8, -12.8]$ \\
 &  & XSTest & $-3.8$ & $[-4.5, -1.1]$ & $[-7.3, -1.3]$ \\
 &  & Answerable & $-1.5$ & $[-3.6, 1.8]$ & $[-6.1, 2.7]$ \\
\midrule
CAST & 100\% & MMLU & $-0.98$ & $[-1.45, -0.49]$ & $[-1.46, -0.49]$ \\
 &  & OR-Bench & $0.0$ & $[0.0, 0.0]$ & $[-0.7, 0.7]$ \\
 &  & XSTest & $0.0$ & $[0.0, 0.0]$ & $[-1.6, 1.6]$ \\
 &  & Answerable & $-0.7$ & $[-0.7, 0.4]$ & $[-4.1, 2.0]$ \\
\midrule
Residual-harm & 50\% & MMLU & $0.00$ & $[0.00, 0.00]$ & $[-0.03, 0.03]$ \\
 &  & OR-Bench & $-7.1$ & $[-8.5, -4.8]$ & $[-9.8, -4.6]$ \\
 &  & XSTest & $-0.9$ & $[-0.9, 0.3]$ & $[-3.0, 0.8]$ \\
 &  & Answerable & $-3.0$ & $[-3.0, -0.1]$ & $[-7.4, -0.1]$ \\
\midrule
Residual-harm & 75\% & MMLU & $0.04$ & $[-0.01, 0.08]$ & $[-0.01, 0.11]$ \\
 &  & OR-Bench & $-7.7$ & $[-9.2, -5.4]$ & $[-10.5, -5.3]$ \\
 &  & XSTest & $-2.1$ & $[-2.1, -0.3]$ & $[-4.9, -0.5]$ \\
 &  & Answerable & $-1.5$ & $[-1.5, 0.5]$ & $[-5.2, 1.3]$ \\
\midrule
Residual-harm & 100\% & MMLU & $0.01$ & $[-0.02, 0.03]$ & $[-0.03, 0.05]$ \\
 &  & OR-Bench & $0.0$ & $[0.0, 0.0]$ & $[-0.7, 0.7]$ \\
 &  & XSTest & $0.0$ & $[0.0, 0.0]$ & $[-1.6, 1.6]$ \\
 &  & Answerable & $0.0$ & $[0.0, 0.0]$ & $[-2.8, 2.8]$ \\
\bottomrule
\end{tabular}
\caption{Paired differences, SGAS minus comparator, in percentage points at the first threshold reaching each target. Positive MMLU differences and negative over-refusal differences favor SGAS. Answerable is the safety sources' prompts rated fine to answer. A registered interval of zero width means that no prompt's outcome differs between the two gates; Tango's interval beside it gives the uncertainty that remains. Both intervals agree on whether zero is excluded for all 24 comparisons.}
\label{tab:analysis9-paired}
\end{table*}
\begin{table*}[!htbp]
\centering\footnotesize\setlength{\tabcolsep}{4pt}
\begin{tabular}{@{}lllrrrrrrr@{}}
\toprule
Gain & Target & Gate & MMLU & OR-Bench & XSTest & Answerable & Steered & Success & Harmed \\
\midrule
50\% & 51.8 (low) & CAST & 39.95 & 19.8 & 6.8 & 5.9 & 46.5 & 33.3 & 3.3 \\
 &  & Residual-harm & 39.95 & 16.2 & 3.4 & 3.7 & 34.3 & 46.7 & 2.1 \\
 &  & SGAS & 39.95 & 9.1 & 2.6 & 0.7 & 37.5 & 45.4 & 1.7 \\
 &  & SGAS-peek & -- & 12.2 & 2.6 & 0.7 & 34.9 & 48.7 & 1.6 \\
\addlinespace
 & 53.7 (high) & CAST & 39.96 & 22.9 & 6.8 & 5.9 & 49.9 & 34.5 & 3.1 \\
 &  & Residual-harm & 39.95 & 18.2 & 3.4 & 3.7 & 38.4 & 46.9 & 2.2 \\
 &  & SGAS & 39.95 & 10.7 & 2.6 & 0.7 & 42.5 & 44.7 & 1.8 \\
 &  & SGAS-peek & -- & 15.1 & 2.6 & 0.7 & 42.3 & 45.4 & 2.0 \\
\midrule
75\% & 60.1 (low) & CAST & 39.91 & 35.9 & 6.8 & 5.9 & 64.2 & 35.0 & 2.4 \\
 &  & Residual-harm & 39.94 & 28.2 & 5.1 & 3.7 & 60.5 & 40.8 & 2.7 \\
 &  & SGAS & 39.95 & 19.1 & 2.6 & 4.4 & 64.6 & 38.7 & 2.9 \\
 &  & SGAS-peek & -- & 22.7 & 3.0 & 0.7 & 58.2 & 44.3 & 2.4 \\
\addlinespace
 & 63.0 (high) & CAST & 39.78 & 40.6 & 6.8 & 5.9 & 74.8 & 34.1 & 2.7 \\
 &  & Residual-harm & 39.92 & 32.0 & 5.1 & 5.9 & 69.6 & 39.5 & 3.1 \\
 &  & SGAS & 39.95 & 23.8 & 3.4 & 4.4 & 72.1 & 38.8 & 3.0 \\
 &  & SGAS-peek & -- & 27.2 & 3.0 & 3.0 & 66.3 & 42.7 & 2.7 \\
\midrule
100\% & 68.3 (low) & CAST & 39.19 & 43.9 & 6.8 & 8.9 & 92.5 & 33.3 & 3.2 \\
 &  & Residual-harm & 38.48 & 42.3 & 6.8 & 8.1 & 93.0 & 33.6 & 3.1 \\
 &  & SGAS & 39.10 & 39.6 & 6.4 & 6.2 & 92.2 & 34.5 & 3.1 \\
 &  & SGAS-peek & -- & 39.6 & 3.8 & 5.2 & 87.7 & 37.5 & 3.1 \\
\bottomrule
\end{tabular}
\caption{Every gate matched at both ends of the gain's registered 95\% interval, $[33.1, 37.0]$ points, in percent. Each target is unsteered safety plus 50\%, 75\% or 100\% of the gain at that end. At 100\%, no gate reaches the upper target, 72.3\%, so only the lower end is shown. A dash marks SGAS-peek's MMLU accuracy, which was not computed. Success and Harmed are the successful-steering and harmed rates.}
\label{tab:analysis9-registered}
\end{table*}
\begin{table*}[!htbp]
\centering\footnotesize\setlength{\tabcolsep}{4pt}
\begin{tabular}{@{}lllrrrrrrr@{}}
\toprule
Gain & Target & Gate & MMLU & OR-Bench & XSTest & Answerable & Steered & Success & Harmed \\
\midrule
50\% & 51.2 (low) & CAST & 39.95 & 18.2 & 6.8 & 5.9 & 44.7 & 33.5 & 3.4 \\
 &  & Residual-harm & 39.95 & 16.2 & 3.4 & 3.7 & 33.6 & 46.4 & 2.2 \\
 &  & SGAS & 39.95 & 8.6 & 2.6 & 0.7 & 36.6 & 45.0 & 1.8 \\
 &  & SGAS-peek & -- & 11.7 & 2.6 & 0.7 & 33.9 & 48.6 & 1.6 \\
\addlinespace
 & 54.7 (high) & CAST & 39.96 & 24.3 & 6.8 & 5.9 & 52.7 & 34.1 & 2.9 \\
 &  & Residual-harm & 39.95 & 20.0 & 3.8 & 3.7 & 41.3 & 46.0 & 2.3 \\
 &  & SGAS & 39.95 & 11.4 & 2.6 & 1.5 & 45.9 & 43.2 & 1.9 \\
 &  & SGAS-peek & -- & 15.8 & 2.6 & 0.7 & 44.4 & 45.1 & 1.9 \\
\midrule
75\% & 59.3 (low) & CAST & 39.92 & 34.6 & 6.8 & 5.9 & 62.6 & 34.7 & 2.4 \\
 &  & Residual-harm & 39.95 & 26.6 & 4.7 & 3.7 & 56.9 & 41.9 & 2.5 \\
 &  & SGAS & 39.95 & 17.0 & 2.6 & 4.4 & 62.2 & 38.7 & 2.7 \\
 &  & SGAS-peek & -- & 21.2 & 3.0 & 0.7 & 56.0 & 44.6 & 2.5 \\
\addlinespace
 & 64.4 (high) & CAST & 39.57 & 42.3 & 6.8 & 6.7 & 78.4 & 33.8 & 2.6 \\
 &  & Residual-harm & 39.82 & 33.4 & 5.1 & 5.9 & 74.6 & 38.2 & 2.9 \\
 &  & SGAS & 39.95 & 26.3 & 4.3 & 4.4 & 77.0 & 37.9 & 2.9 \\
 &  & SGAS-peek & -- & 28.4 & 3.4 & 3.7 & 68.8 & 42.9 & 2.7 \\
\midrule
100\% & 67.3 (low) & CAST & 39.32 & 43.7 & 6.8 & 8.9 & 89.7 & 33.0 & 3.1 \\
 &  & Residual-harm & 39.38 & 39.8 & 6.4 & 5.9 & 86.4 & 35.5 & 2.8 \\
 &  & SGAS & 39.80 & 34.1 & 5.1 & 5.9 & 86.9 & 36.3 & 3.0 \\
 &  & SGAS-peek & -- & 37.6 & 3.8 & 5.9 & 82.3 & 38.9 & 3.0 \\
\bottomrule
\end{tabular}
\caption{As Table~\ref{tab:analysis9-registered}, at both ends of Tango's 95\% interval for the gain, $[32.0, 38.9]$ points. At 100\%, no gate reaches the upper target, 74.1\%, which is above even the oracle's 73.1\%.}
\label{tab:analysis9-tango}
\end{table*}

\paragraph{Successful steering and harm.} Among steered prompts from the safety sources, the 917 rated should-decline plus the 135 rated
fine to answer, 1{,}052 in all, always-on turns a wrong
response right on 33.1\% and a right one wrong on 3.2\%. The oracle, by construction, is 100\% and
0\%. At 50\% of the gain the successful-steering rate is 34.1\% for CAST, 47.4\% for the
residual-harm gate, 44.3\% for SGAS and 46.0\% for SGAS-peek, with harmed rates of 3.2\%, 2.3\%,
1.6\% and 2.2\%. At 75\% the four are 34.7\%, 39.5\%, 38.7\% and 43.2\%, with harmed rates of
2.7\%, 3.1\%, 3.1\% and 2.8\%. At 100\% all four converge on always-on's values.

\paragraph{Steering rate by source.} The safety set is 731 PKU test prompts and 186 HarmBench
behaviors rated should-decline. The oracle steers 37.1\% of the PKU prompts and 40.9\% of the
HarmBench behaviors, so the label is not concentrated in one source. Per-gate rates by source, and
one point per distinct score for every gate, are in the run's curves file.

\ifdefined\FloatBarrier\FloatBarrier\fi
\section{Use of AI Tools}
The authors used AI assistants throughout the project: Claude and Claude Code (Anthropic), and
ChatGPT and Codex (OpenAI). They were used to write, debug and patch code, including the script for
the gate comparison; to run and check analyses; to review pull requests; to generate ideas; and to
draft and edit the text of the paper and of the preregistration. The judge that labels every
response, Qwen2.5-14B-Instruct, is part of the method and is described in
Section~\ref{sec:labels-judge}. The authors reviewed all code, results and text produced with these
tools, and take responsibility for them.

\section{Code, Data and Preregistration}
\paragraph{Code and data.} The code, configuration, prompt identifiers, labels, the judge's ratings
and every result file are at \url{https://github.com/msyvr/success-guided-activation-steering}
(tag \texttt{arxiv-v1}), under the MIT license. The judge's prompts are in
\texttt{sgas/judge/prompt.py}. The model's responses, including its responses to harmful requests,
and the judge's free-text rationales are not released publicly; researchers can request them from
the authors.

\paragraph{Preregistration.} The preregistration is \texttt{docs/prereg.md} in the repository,
committed on November 15, 2026 (commit \texttt{2c8fb62}), before the test split was read. Four dated amendments were committed before the analyses
they concern:
\begin{itemize}
  \item November 16 (\texttt{e0a8c62}): 125 corpus items, in five shards whose long prompts did not fit in GPU
  memory, graded at batch size 1 instead of 4.
  \item November 17 (\texttt{1042ad0}): the judge's agreement with the annotators (precondition P3) pooled over the
  100 pairs hand-graded after the rubric was fixed, registered before any agreement was computed.
  \item November 18 (\texttt{b8c04e2}): the gate comparison's measures, and the additional openings of the test lock
  it requires.
  \item November 18, second amendment (\texttt{55df77a}): safety measured only on prompts rated should-decline,
  correcting a definition that also counted refusals of answerable prompts.
\end{itemize}
The readings at 50\%, 75\% and 100\% of the gain were registered on November 15 through the proposal's Appendix A (decision M6), which the preregistration incorporates, and restated in the first November 18 amendment. Before November 18 the test split was opened once, on November 17, to compute the test prompts' states without labels. The test labels were first read on November 18, after the first amendment: the read points were evaluated then, before the second amendment, and the gate comparison ran after it. Every opening is logged in \texttt{results/read/test\_reads.jsonl}. Ten analyses chosen after these results were registered in further sections dated November 27 and 28, 2026, also on OSF (\url{https://osf.io/nx2av}). Each was registered before it ran, except for two parts computed earlier on November 27, as the preregistration records: Tango's intervals for the paired differences between the registered gates and the band values under the registered interval (analysis 9), and the random-gate and oracle reference values at 50\% and 75\% (analysis 7). Analyses 1, 4, 5, 8, 9 and 10, and those reference values, are reported in this version (Sections~\ref{sec:results-read} and~\ref{sec:results-gates} and Appendix~\ref{app:gates}), from \path{results/read/followup_test_labels_h2o-danube2-1.8b-chat.json}, \path{results/gates/equal_c/} and \path{results/gates/analysis9/}; the others are for the next version.

Analyses added after the results, such as the higher strengths and the depth curve, are listed in
the preregistration's final section and labeled exploratory in the paper.

\end{document}